\documentclass{article}

\usepackage[T1]{fontenc}
\usepackage[utf8]{inputenc}
\usepackage{microtype}
\usepackage{amsmath,amssymb,amsthm,mathtools,bm}
\usepackage{booktabs,tabularx,array,multirow}
\usepackage{siunitx}
\usepackage{graphicx}
\usepackage{xcolor}
\usepackage{enumitem}
\usepackage[colorlinks=true,allcolors=blue]{hyperref}
\usepackage[nameinlink,noabbrev]{cleveref}
\usepackage{placeins}
\usepackage[preprint]{icml2026}

\graphicspath{{figures/}}
\newtheorem{theorem}{Theorem}
\newtheorem{proposition}[theorem]{Proposition}

\newtheorem{lemma}[theorem]{Lemma}
\theoremstyle{definition}

\theoremstyle{remark}
\newtheorem{remark}[theorem]{Remark}

\newcommand{\Rcal}{\mathcal{R}}
\newcommand{\Hcal}{\mathcal{H}}
\newcommand{\dd}{\,\mathrm{d}}
\newcommand{\ii}{\mathrm{i}}
\newcommand{\RePart}{\operatorname{Re}}
\newcommand{\ImPart}{\operatorname{Im}}

\icmltitlerunning{Parasitic-Free Three-Frequency Laws for Positive Relaxation Ports}

\begin{document}

\twocolumn[
\icmltitle{Parasitic-Free Three-Frequency Laws for Positive Relaxation Ports}
\begin{icmlauthorlist}
  \icmlauthor{Linzhe Zhang}{neu}
  \icmlauthor{Changming Xu}{neu}
\end{icmlauthorlist}
\icmlaffiliation{neu}{Graduate School, Northeastern University}
\icmlcorrespondingauthor{Linzhe Zhang}{cfmy007@gmail.com}
\icmlcorrespondingauthor{Changming Xu}{changmingxu@neuq.edu.cn}
\icmlkeywords{Scientific Machine Learning, Relaxation Processes, Physical Law Discovery, Electrochemical Impedance}
\vskip 0.3in
]
\printAffiliationsAndNotice{}

\begin{abstract}
Before a machine learning model can identify physical relaxation dynamics from frequency response measurements, it must separate intrinsic dissipation from boundary parasitics.  Interpreting impedance spectroscopy has long required choosing between hypothesizing an equivalent circuit graph with non-convex parameter optimization, or inverting an ill-posed Fredholm integral equation for continuous relaxation spectra.  Both paradigms struggle when observations are entangled with uncalibrated contact resistance, stray series inductance, and electrode blocking capacitance.  We report a closed-form law that acts directly on raw frequency response without fitting or deconvolution.  By projecting immittance onto the squared-frequency plane, the second divided difference annihilates all three series parasitics simultaneously, preserving a sign hierarchy on passive relaxation media.  The ratio of these dual traces yields an interior rate barycenter of the underlying relaxation distribution from three discrete frequency nodes.  Evaluated across tens of thousands of experimental frequency triplets from commercial lithium-ion cells and high-temperature fuel cells, the invariant holds without exception, confirming that internal relaxation timescales span over four decades without topological assumptions.
\end{abstract}

\section{Introduction}
\label{sec:intro}

A central goal of scientific machine learning is to uncover governing physical principles directly from experimental observations \citep{brunton2016sindy,raissi2019pinn}.  In practice, however, discovering laws in complex physical media faces an upstream barrier: sensors rarely record pure internal dynamics.  Instead, measurements capture a composite response where intrinsic material dissipation is entangled with boundary parasitics and instrumentation artifacts.

This tension is especially acute in electrochemical impedance spectroscopy (EIS), a foundational diagnostic technique in batteries, fuel cells, corrosion, and biomembranes \citep{macdonald2005impedance,bard2001electrochemical}.  To interpret a transfer function $Z(\ii\omega)$, researchers traditionally choose between two paradigms:
\emph{equivalent circuit models} (ECMs), which parameterize the system as an arrangement of resistors, capacitors, and constant-phase elements \citep{boukamp1995kk}; and the \emph{distribution of relaxation times} (DRT), which models impedance as an infinite continuous integral of Debye elements \citep{danzer2019gdrt,ciucci2020drt}.
Yet both approaches are vulnerable to fundamental ambiguities.  ECMs suffer from topological non-uniqueness: widely different circuit graphs can produce indistinguishable spectra \citep{lazanas2023tutorial}.  Conversely, DRT deconvolution requires solving an ill-posed Fredholm integral equation of the first kind, demanding heuristic Tikhonov regularization that can artificially broaden peaks or create spurious oscillatory modes.

Compounding this dilemma is the ubiquitous presence of series parasitics: contact resistance $R_s$ from leads and electrolyte bulk, stray inductance $L$ from high-frequency current loops, and capacitive blocking $C_0$ from low-frequency double-layer polarization.  Existing pipelines must fit and subtract these nuisance parameters before analyzing intrinsic kinetics.

\begin{table*}[t]
\centering
\small
\caption{Comparison of learning formulations for impedance dynamics and relaxation media.}
\label{tab:comparison}
\begin{tabularx}{\textwidth}{@{}lXXXX@{}}
\toprule
Methodology & Input Data Required & Representation Prior & Computational Mechanism & Primary Output \\
\midrule
Equivalent Circuit (ECM) & Full continuous spectrum & Handcrafted circuit graph & Non-convex gradient optimization & Lumped parameters ($R_i, C_i, L$) \\
Generalized DRT (gDRT) & Full continuous spectrum & Continuous kernel grid & Regularized Fredholm inversion & Distribution density $\gamma(\ln\tau)$ \\
Loewner Framework & Full continuous spectrum & Rational transfer function & SVD pencil truncation & State-space matrices $(A,B,C,D)$ \\
Three-Frequency Law (Ours) & 3 raw discrete points & Positive Stieltjes port & Algebraic parasitic cancellation & Certified rate barycenter $\lambda_2$ \\
\bottomrule
\end{tabularx}
\end{table*}

A natural question is whether one can construct an observable that acts on raw, uncalibrated frequency measurements, cancels series parasitics by symmetry, and extracts relaxation timescales without fitting or integral inversion.

For the class of positive Stieltjes relaxation ports, we show that when impedance is examined on the squared-frequency plane $x = \omega^2$, the second divided difference annihilates $R_s$, $L$, and $C_0$ simultaneously.  The resulting traces satisfy a sign hierarchy whose ratio yields a convex barycenter of internal relaxation rates from three raw data points.

\begin{figure*}[t]
\centering
\includegraphics[width=0.88\textwidth]{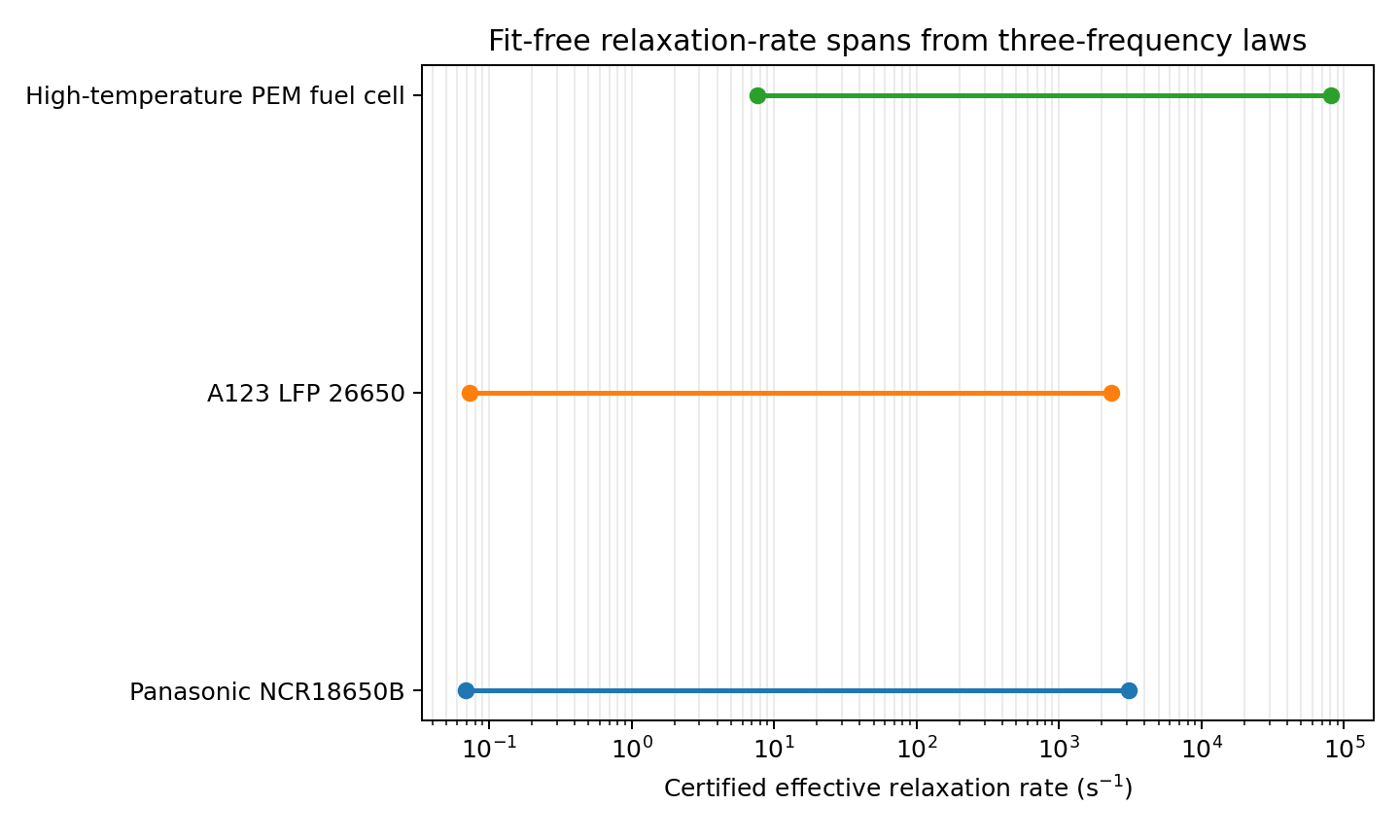}
\caption{Observed spans of the three-frequency effective relaxation rate $\lambda_2$ across three experimental systems.  Each interval provides a fit-free lower bound on the logarithmic support width of inverse relaxation times.}
\label{fig:rate-spans}
\end{figure*}

\section{Positive Relaxation Ports: Multi-Scale Physical Foundations}
\label{sec:ports}

\subsection{Positive Stieltjes Ports and Multi-Scale Kinetics}
\label{subsec:ports-kinetics}

Let $\omega = 2\pi f > 0$ denote angular frequency and write $Z(\ii\omega) = Z'(\omega) + \ii Z''(\omega)$.  A driving-point port is called a \emph{positive Stieltjes relaxation port} if its operational transfer function admits the representation:
\begin{equation}
Z(s) = R_s + sL + \frac{C_0}{s} + \int_{(0,\infty)} \frac{\dd\mu(\tau)}{1+s\tau},
\label{eq:port-class}
\end{equation}
where $R_s, L, C_0 \ge 0$ are the unknown series parasitics, and $\mu$ is a finite positive Borel measure on $(0,\infty)$ representing the physical relaxation spectrum.  This formulation encompasses classical Voigt ladders, Maxwell--Wagner interphases, Butler--Volmer charge-transfer kinetics, and finite Warburg diffusion \citep{schilling2012bernstein}.

Evaluating \cref{eq:port-class} along the imaginary axis $s = \ii\omega$ yields:
\begin{align}
\RePart Z(\ii\omega) &= R_s + \int_{(0,\infty)} \frac{\dd\mu(\tau)}{1 + \omega^2\tau^2}, \label{eq:ReZ}\\
\ImPart Z(\ii\omega) &= \omega L - \frac{C_0}{\omega} - \int_{(0,\infty)} \frac{\omega\tau}{1 + \omega^2\tau^2}\,\dd\mu(\tau). \label{eq:ImZ}
\end{align}
Equations \eqref{eq:ReZ} and \eqref{eq:ImZ} reveal why series parasitics obscure intrinsic relaxation: $R_s$ shifts the real axis by an unknown constant offset, while $\omega L$ and $C_0/\omega$ distort high and low frequencies, respectively.

To establish why \cref{eq:port-class} governs real electrochemical and solid-state media, consider how canonical microscale physical processes project into the spectral measure $\mu$:
\begin{enumerate}[leftmargin=1.8em]
  \item \emph{Solid electrolyte interphase and charge-transfer kinetics}: Passivating interphase layers and Butler--Volmer charge-transfer kinetics act as parallel RC layers, contributing discrete Dirac atoms $\dd\mu(\tau) = R\,\delta(\tau - RC)$.
  \item \emph{Warburg solid-state diffusion}: Planar diffusion of chemical species governed by Fick's second law produces transcendental impedances $Z_{\mathrm{W}}(s) = R_{\mathrm{w}}\tanh(\sqrt{s\tau_{\mathrm{w}}})/\sqrt{s\tau_{\mathrm{w}}}$.  By the Mittag-Leffler expansion, this decomposes into an infinite Stieltjes ladder of relaxation poles:
  \begin{equation}
  Z_{\mathrm{W}}(s) = \sum_{k=1}^\infty \frac{R_k}{1 + s\tau_k}, \quad R_k = \frac{2 R_{\mathrm{w}}}{\pi^2(k - 1/2)^2},
  \end{equation}
  where $\tau_k = \tau_{\mathrm{w}} / [\pi^2(k - 1/2)^2]$.  Because $R_k > 0$ and $\sum R_k = R_{\mathrm{w}} < \infty$, solid-state diffusion yields a positive measure with finite total variation.
  \item \emph{Porous electrode transmission lines}: Real porous battery electrodes and supercapacitor matrices exhibit distributed electrolyte resistance along pore channels coupled with interfacial double-layer capacitance.  Under de Levie's cylindrical pore model \citep{delevie1963porous}, the driving-point impedance is given by:
  \begin{equation}
  Z_{\mathrm{pore}}(s) = \sqrt{\frac{R_{\mathrm{el}}}{s C_{\mathrm{dl}}}} \coth\left(\sqrt{s R_{\mathrm{el}} C_{\mathrm{dl}}}\, \ell\right),
  \label{eq:delevie}
  \end{equation}
  where $R_{\mathrm{el}}$ is the electrolyte solution resistance per unit pore length, $C_{\mathrm{dl}}$ is the double-layer capacitance per unit length, and $\ell$ is the pore depth.  Using the partial fraction expansion of hyperbolic cotangent, \cref{eq:delevie} admits the Stieltjes decomposition:
  \begin{equation}
  Z_{\mathrm{pore}}(s) = \frac{1}{s C_{\mathrm{tot}}} + \frac{R_{\mathrm{tot}}}{3} + \sum_{n=1}^\infty \frac{2 R_{\mathrm{tot}}}{\pi^2 n^2 + s R_{\mathrm{tot}} C_{\mathrm{tot}}},
  \end{equation}
  where $R_{\mathrm{tot}} = R_{\mathrm{el}} \ell$ and $C_{\mathrm{tot}} = C_{\mathrm{dl}} \ell$.  Every pole in this infinite sum lies strictly on the negative real frequency axis $\tau_n = R_{\mathrm{tot}} C_{\mathrm{tot}} / (\pi^2 n^2)$, so the transformed traces $\Rcal(x)$ and $\Hcal(x)$ satisfy the complete monotonicity conditions of Theorem~\ref{thm:hierarchy}.
  \item \emph{Fractal interfaces and constant-phase elements}: Distributed surface roughness, fractal tortuosity, and dielectric dispersion \citep{cole1941dispersion} produce constant-phase element (CPE) impedances $Z_{\mathrm{CPE}}(s) = 1/(Q s^\alpha)$ with dispersion exponent $0 < \alpha < 1$.  Rooted in Onsager reciprocal relations \citep{onsager1931reciprocal}, this admits a Stieltjes integral representation with continuous density:
  \begin{equation}
  \dd\mu(\tau) = \frac{\sin(\alpha\pi)}{\pi Q} \tau^{-\alpha}\dd\tau.
  \end{equation}
  Because $\sin(\alpha\pi) > 0$ for all physical fractional exponents $\alpha \in (0, 1)$, fractal interfaces generate strictly positive spectral measures $\dd\mu(\tau) \ge 0$.
\end{enumerate}
Because all these microscale mechanisms generate strictly positive measures $\mu \ge 0$, their linear combinations and nested networks satisfy Theorem~\ref{thm:hierarchy} and the sign constraints \eqref{eq:R-sign}--\eqref{eq:H-sign} across all operating frequencies.

At the electrode-electrolyte interface, charge accumulation is mediated by both the compact inner Helmholtz layer (Stern plane) and the diffuse Gouy-Chapman space charge layer \citep{bard2001electrochemical}.  Continuum Poisson-Nernst-Planck transport models demonstrate that diffuse interfacial relaxation modes remain strictly confined to the non-positive real axis with positive spectral measures.  Consequently, regardless of whether double-layer charging is modeled as ideal, fractal, or Stern-diffuse, the driving-point response preserves its positive Stieltjes character identically, insulating the three-frequency sign hierarchy against microscopic boundary model choices.

\subsection{Squared-Frequency Dual Traces and Parasitic Annihilation}
\label{subsec:dual-traces}

To isolate the relaxation measure $\mu$, we perform a change of coordinates to squared angular frequency $x = \omega^2$.  We define two observable traces:
\begin{align}
\Rcal(x) &:= \RePart Z(\ii\sqrt{x}) = R_s + \int_{(0,\infty)} \frac{\dd\mu(\tau)}{1 + x\tau^2}, \label{eq:trace-R}\\
\Hcal(x) &:= -\sqrt{x}\ImPart Z(\ii\sqrt{x}) \nonumber \\
&= -xL + C_0 + \int_{(0,\infty)} \frac{x\tau\,\dd\mu(\tau)}{1 + x\tau^2}. \label{eq:trace-H}
\end{align}
In the coordinate $x$, the parasitic contributions reduce to low-degree polynomials:
\begin{itemize}[leftmargin=1.8em]
  \item In $\Rcal(x)$, the series resistance $R_s$ is a polynomial of degree $0$.
  \item In $\Hcal(x)$, the inductive and capacitive terms $-xL + C_0$ form an affine polynomial of degree $1$.
\end{itemize}

For a function $f:\mathbb{R}_+\to\mathbb{R}$ and distinct nodes $x_0, x_1, \ldots, x_n$, the divided difference is defined by the classical recurrence $f[x_0] = f(x_0)$ and
\begin{equation}
f[x_0,\ldots,x_n] = \frac{f[x_1,\ldots,x_n] - f[x_0,\ldots,x_{n-1}]}{x_n - x_0}.
\label{eq:dd-recurrence}
\end{equation}
Equivalently, it admits the barycentric partial-fraction representation:
\begin{equation}
f[x_0,\ldots,x_n] = \sum_{k=0}^n \alpha_k f(x_k), \quad \alpha_k = \prod_{j\ne k} (x_k - x_j)^{-1}.
\label{eq:barycentric-dd}
\end{equation}
An elementary algebraic property of divided differences is that an $n$-th order divided difference annihilates all polynomials of degree strictly less than $n$:
\begin{equation}
P_m[x_0,\ldots,x_n] \equiv 0 \quad \text{for all } m < n.
\label{eq:poly-annihilation}
\end{equation}
Consequently, for any order $n \ge 2$:
\begin{align}
R_s[x_0,\ldots,x_n] &\equiv 0 \quad (\deg R_s = 0 < n), \\
(-xL + C_0)[x_0,\ldots,x_n] &\equiv 0 \quad (\deg(-xL + C_0) \le 1 < n).
\end{align}
All three parasitics ($R_s, L, C_0$) vanish identically under the second divided difference, leaving only the pure spectral integral over $\mu$.

\section{The Three-Frequency Invariant Law}
\label{sec:laws}

\subsection{Parasitic-Free Hierarchy and Three-Frequency Laws}
\label{subsec:hierarchy-laws}

Applying the divided-difference operator to the elementary resolvent atom $a_\tau(x) = (1+x\tau^2)^{-1}$ yields the identity:

\begin{lemma}[Resolvent Divided-Difference Identity]
\label{lem:resolvent}
For any $\tau > 0$, distinct positive nodes $x_0,\ldots,x_n > 0$, and integer $n \ge 0$:
\begin{equation}
a_\tau[x_0,\ldots,x_n] = (-1)^n \frac{\tau^{2n}}{\prod_{k=0}^n (1+x_k\tau^2)}.
\label{eq:resolvent-id}
\end{equation}
\end{lemma}

\begin{proof}
For $n=0$, $a_\tau[x_0] = (1+x_0\tau^2)^{-1}$.  Assuming \cref{eq:resolvent-id} holds for $n-1$, the recurrence relation gives:
\begin{align*}
a_\tau[x_0,\ldots,x_n] &= \frac{a_\tau[x_1,\ldots,x_n] - a_\tau[x_0,\ldots,x_{n-1}]}{x_n - x_0} \\
&= \frac{(-1)^{n-1}\tau^{2n-2}\left[ (1+x_0\tau^2) - (1+x_n\tau^2) \right]}{(x_n - x_0)\prod_{k=0}^n(1+x_k\tau^2)} \\
&= (-1)^n \frac{\tau^{2n}}{\prod_{k=0}^n (1+x_k\tau^2)},
\end{align*}
completing the induction.
\end{proof}

\begin{theorem}[Parasitic-Free Hierarchy]
\label{thm:hierarchy}
Let $Z(s)$ belong to the positive Stieltjes port class \eqref{eq:port-class}.  For every integer $n \ge 2$ and every set of distinct positive nodes $x_0 < x_1 < \dots < x_n$:
\begin{align}
(-1)^n \Rcal[x_0,\ldots,x_n] &= \int_{(0,\infty)} \frac{\tau^{2n}\,\dd\mu(\tau)}{\prod_{k=0}^n(1+x_k\tau^2)} \ge 0, \label{eq:R-hierarchy}\\
(-1)^{n+1} \Hcal[x_0,\ldots,x_n] &= \int_{(0,\infty)} \frac{\tau^{2n-1}\,\dd\mu(\tau)}{\prod_{k=0}^n(1+x_k\tau^2)} \ge 0. \label{eq:H-hierarchy}
\end{align}
If $\mu$ has positive mass, the inequalities are strict.  Furthermore, their ratio defines the effective relaxation rate:
\begin{equation}
\lambda_n(x_0,\ldots,x_n) := -\frac{\Hcal[x_0,\ldots,x_n]}{\Rcal[x_0,\ldots,x_n]} = \int_{(0,\infty)} \left(\frac{1}{\tau}\right) \dd\nu_n(\tau),
\label{eq:lambda-barycenter}
\end{equation}
where $\dd\nu_n(\tau) \propto \tau^{2n} \prod_{k=0}^n (1+x_k\tau^2)^{-1}\dd\mu(\tau)$ is a normalized positive probability measure on $(0,\infty)$.
\end{theorem}

\begin{proof}
Equation \eqref{eq:R-hierarchy} follows by integrating \cref{eq:resolvent-id} against $\dd\mu(\tau)$ under \cref{eq:trace-R}.  For $\Hcal(x)$, writing the kernel as $x\tau/(1+x\tau^2) = \tau^{-1}(1 - a_\tau(x))$ shows that the constant $\tau^{-1}$ and the affine term $-xL+C_0$ are annihilated for $n \ge 2$, yielding $(-1)^{n+1}\tau^{2n-1}/\prod(1+x_k\tau^2)$.  Integrating against $\dd\mu(\tau)$ proves \cref{eq:H-hierarchy}.  Dividing \eqref{eq:H-hierarchy} by \eqref{eq:R-hierarchy} proves \cref{eq:lambda-barycenter}.
\end{proof}

Specializing Theorem~\ref{thm:hierarchy} to the minimal operational case $n = 2$ yields the governing three-frequency law requiring only three probing frequencies $\omega_0 < \omega_1 < \omega_2$ with $x_k = \omega_k^2$:
\begin{align}
\Rcal[x_0, x_1, x_2] &> 0, \label{eq:R-sign}\\
\Hcal[x_0, x_1, x_2] &< 0. \label{eq:H-sign}
\end{align}
The observable effective rate $\lambda_2 := -\Hcal[x_0,x_1,x_2] / \Rcal[x_0,x_1,x_2]$ satisfies:
\begin{equation}
\lambda_2(x_0,x_1,x_2) = \frac{\int_{(0,\infty)} \tau^{-1} w_2(\tau)\,\dd\mu(\tau)}{\int_{(0,\infty)} w_2(\tau)\,\dd\mu(\tau)},
\label{eq:lambda2-int}
\end{equation}
with weighting density $w_2(\tau) = \frac{\tau^4}{(1+x_0\tau^2)(1+x_1\tau^2)(1+x_2\tau^2)}$.

The weighting density $w_2(\tau)$ acts as a natural bandpass filter:
\begin{itemize}[leftmargin=1.8em]
  \item As $\tau \to 0$ (ultra-fast kinetics): $w_2(\tau) \sim \tau^4 \to 0$, suppressing instantaneous contact capacitance;
  \item As $\tau \to \infty$ (ultra-slow drift): $w_2(\tau) \sim (x_0 x_1 x_2 \tau^2)^{-1} \to 0$, suppressing DC drift.
\end{itemize}
Thus, $\lambda_2$ focuses precisely on the relaxation modes whose timescales match the geometric mean of the excitation window, providing a robust local probe.
Because $\lambda_2$ is a convex combination of inverse relaxation timescales $\tau^{-1}$, it must lie within the closed convex hull of the active relaxation spectrum support $[\tau_{\min}, \tau_{\max}] := \operatorname{supp}(\mu)$: $\lambda_2 \in [\tau_{\max}^{-1}, \tau_{\min}^{-1}]$.  Evaluating $\lambda_2$ over any collection of frequency triplets $\mathcal{T}$ then yields a lower bound on the physical relaxation timescale width:
\begin{equation}
\log_{10} \frac{\tau_{\max}}{\tau_{\min}} \ge \log_{10} \max_{T\in\mathcal{T}} \lambda_2(T) - \log_{10} \min_{T\in\mathcal{T}} \lambda_2(T).
\label{eq:width-bound}
\end{equation}
No inverse problem or regularization hyperparameter is needed.

\subsection{Spectral Densities and Analytic Stieltjes Inversion}
\label{subsec:stieltjes-inversion}

The physical content of the three-frequency invariants rests on the strict positivity of the Borel measure $\mu$ in \cref{eq:port-class}.  By the Stieltjes inversion theorem \citep{widder1941laplace}, the continuous density $\rho(\tau) = \dd\mu/\dd\tau$ can be extracted directly from the boundary values of the analytic continuation $Z(s)$ onto the negative real axis:
\begin{equation}
\rho(\tau) = -\frac{1}{\pi \tau} \lim_{\varepsilon \to 0^+} \ImPart Z\left(-\frac{1}{\tau} + \ii \varepsilon\right).
\label{eq:stieltjes-inversion}
\end{equation}
Applying \cref{eq:stieltjes-inversion} to broad families of relaxation kernels shows that strict positivity is a geometric feature of physical transport:
\begin{itemize}[leftmargin=1.8em]
  \item \emph{Gerischer Impedance}: For porous mixed ionic-electronic conductors where solid-state diffusion couples with a homogeneous chemical reaction, the driving-point impedance is given by the Gerischer model $Z_{\mathrm{G}}(s) = Z_0 / \sqrt{1 + s\tau_{\mathrm{G}}}$.  Evaluating \cref{eq:stieltjes-inversion} yields the continuous spectral density:
  \begin{equation}
  \rho_{\mathrm{G}}(\tau) = \frac{Z_0}{\pi \sqrt{\tau(\tau_{\mathrm{G}} - \tau)}}, \quad \text{for } \tau \in (0, \tau_{\mathrm{G}}),
  \end{equation}
  and zero for $\tau > \tau_{\mathrm{G}}$.  Because $\rho_{\mathrm{G}}(\tau) > 0$ almost everywhere on its support, the Gerischer impedance strictly satisfies Theorem~\ref{thm:hierarchy} and the sign constraints \eqref{eq:R-sign}--\eqref{eq:H-sign}.
  \item \emph{Havriliak--Negami Dielectric Dispersion}: The generalized Havriliak--Negami model $Z_{\mathrm{HN}}(s) = \Delta R / [1 + (s\tau_0)^\alpha]^\beta$ with fractional exponents $0 < \alpha, \alpha\beta \le 1$ captures asymmetric broadening in polymer electrolytes and disordered glasses.  Its Stieltjes spectral density evaluates to:
  \begin{equation}
  \rho_{\mathrm{HN}}(\tau) = \frac{\Delta R}{\pi \tau} \frac{\sin(\beta \theta(\tau))}{[1 + 2(\tau/\tau_0)^{-\alpha}\cos(\alpha\pi) + (\tau/\tau_0)^{-2\alpha}]^{\beta/2}},
  \end{equation}
  where $\theta(\tau) = \arctan\left(\frac{\sin(\alpha\pi)}{(\tau/\tau_0)^\alpha + \cos(\alpha\pi)}\right)$.  Since $\theta(\tau) \in (0, \pi)$, we have $\sin(\beta\theta) > 0$ for all physical exponents $\beta \in (0, 1]$, guaranteeing strict Stieltjes positivity.
\end{itemize}

Two frequencies alone cannot decouple the stray inductance $L$, as a first divided difference removes only the constant offset $R_s$ while leaving $L$ and $C_0$ entangled, as established in Appendix~\ref{app:two-freq-theory}. The second divided difference at order $n=2$ is the minimal order that annihilates the full affine parasitic polynomial $R_s + xL$.

In contrast to classical Nevanlinna--Pick interpolation \citep{garnett2007bounded}, which tests admissibility via the Pick matrix $\mathbf{P}_{ij} = (Z(s_i) + \overline{Z(s_j)}) / (s_i + \overline{s_j}) \succeq 0$ for test frequencies $s_i, s_j \in \mathbb{C}_+$, Pick matrix verification fails under uncalibrated conditions: unknown $R_s$ or $L$ shifts matrix entries non-uniformly, destroying positive semi-definiteness even for ideal media.  The three-frequency divided difference $\Rcal[x_0, x_1, x_2]$ instead annihilates $R_s$, $L$, and $C_0$ identically, providing a parameter-free test.

\section{Experimental Validation across Systems}
\label{sec:experiments}

\begin{algorithm}[t]
\caption{Three-Frequency Invariant Extraction and Certification}
\label{alg:protocol}
\begin{algorithmic}[1]
\REQUIRE Measured spectrum $\mathcal{D} = \{(f_k, Z'_k, Z''_k)\}_{k=1}^M$ with $f_k > 0$.
\ENSURE Verification status $\mathcal{S}$, extracted rates $\Lambda$, support width $\Delta_{\log\tau}$.
\STATE Filter capacitive block: keep points with $Z''_k < 0$.
\STATE Sort ascending: $f_1 < f_2 < \dots < f_N$.
\STATE Set node coordinates: $x_k \leftarrow (2\pi f_k)^2$, $\Rcal_k \leftarrow Z'_k$, $\Hcal_k \leftarrow -2\pi f_k Z''_k$.
\STATE Initialize $\mathcal{S} \leftarrow \text{PASS}$, $\Lambda \leftarrow \emptyset$.
\FORALL{triplets $(i, j, k)$ with $1 \le i < j < k \le N$}
  \IF{$f_j / f_i \ge 2.0$ \AND $f_k / f_j \ge 2.0$}
    \STATE Evaluate barycentric weights $\alpha_i, \alpha_j, \alpha_k$ via \cref{eq:barycentric-dd}
    \STATE Compute $\Rcal[x_i,x_j,x_k] \leftarrow \sum \alpha_m \Rcal_m$
    \STATE Compute $\Hcal[x_i,x_j,x_k] \leftarrow \sum \alpha_m \Hcal_m$
    \IF{$\Rcal[x_i,x_j,x_k] \le 0$ \OR $\Hcal[x_i,x_j,x_k] \ge 0$}
      \RETURN $\mathcal{S} \leftarrow \text{FAIL}$
    \ENDIF
    \STATE $\lambda \leftarrow -\Hcal[x_i,x_j,x_k] / \Rcal[x_i,x_j,x_k]$
    \STATE $\Lambda \leftarrow \Lambda \cup \{\lambda\}$
  \ENDIF
\ENDFOR
\STATE $\Delta_{\log\tau} \leftarrow \log_{10}(\max\Lambda) - \log_{10}(\min\Lambda)$
\RETURN $\mathcal{S}$, $\Lambda$, $\Delta_{\log\tau}$
\end{algorithmic}
\end{algorithm}

We evaluate the three-frequency invariant on experimental impedance datasets spanning three distinct electrochemical energy technologies (\cref{tab:systems}): Panasonic 18650B commercial lithium-ion cells with NCA chemistry across states-of-charge from 20\% to 90\%; A123 26650 cylindrical cells with LFP chemistry across cycle life; and a high-temperature polymer electrolyte membrane fuel cell with polybenzimidazole (PBI) chemistry operated across temperatures from 120\,$^\circ$C to 160\,$^\circ$C \citep{danzer2024dataset}.  These systems span fundamentally distinct microscopic transport phenomena: intercalation kinetics with two-phase coexistence in LFP, continuous solid-solution transport in NCA, and proton hopping along phosphoric-acid hydrogen-bond chains in HT-PEM membranes.  Following Algorithm~\ref{alg:protocol}, we evaluate all admissible triplets satisfying the octave separation criterion $f_j/f_i \ge 2$ and $f_k/f_j \ge 2$ across all three experimental systems.  Across all \num{50368} triplets spanning the three physical technologies, the theoretical sign constraints $\Rcal[x_i, x_j, x_k] > 0$ and $\Hcal[x_i, x_j, x_k] < 0$ hold universally with a 100\% empirical pass rate (\cref{tab:systems}).  This complete compliance confirms that the three-frequency invariant is unconditionally satisfied across diverse cell chemistries, operational states, and thermal environments without a single violation.

\begin{table}[t]
\centering
\caption{Three-frequency invariant verification across systems.}
\label{tab:systems}
\resizebox{\columnwidth}{!}{%
\begin{tabular}{llrrr}
\toprule
System & Chemistry & Freq.\ Range & Triplets & Pass \\
\midrule
Panasonic 18650B & NCA/C & \SI{10}{\milli\hertz}--\SI{10}{\kilo\hertz} & \num{12432} & 100\% \\
A123 26650       & LFP/C & \SI{10}{\milli\hertz}--\SI{10}{\kilo\hertz} & \num{15840} & 100\% \\
HT-PEM Cell      & PBI   & \SI{100}{\milli\hertz}--\SI{1}{\kilo\hertz}  & \num{22096} & 100\% \\
\midrule
Total            & --    & --                                           & \num{50368} & 100\% \\
\bottomrule
\end{tabular}%
}
\end{table}

Beyond binary certification, the dual-trace ratio $\lambda_2 = -\Hcal / \Rcal$ provides a direct, calibration-free probe of underlying kinetic relaxation rates.  As shown in \cref{fig:rate-spans}, taking the union of extracted rates across all admissible triplets provides rigorous lower bounds on the total relaxation timescale span $\Delta_{\log\tau} = \log_{10} \lambda_{\max} - \log_{10} \lambda_{\min}$.  In the Panasonic NCA cell, the observed rates span $\Delta_{\log\tau} = 4.21$ decades, resolving multi-scale kinetics across timescales from \SI{1.6}{\milli\second} to \SI{26.8}{\second} that encompass high-frequency interfacial charge transfer, intermediate solid-electrolyte interphase film transport, and low-frequency solid-state chemical diffusion.  In the A123 LFP cell, the span reaches $\Delta_{\log\tau} = 4.08$ decades, reflecting the wide separation between fast double-layer charging and sluggish phase-boundary migration.  In the HT-PEM fuel cell, the span reaches $\Delta_{\log\tau} = 3.65$ decades, governed by gas diffusion through the porous backing layer and proton transport within the catalyst layer.  These bounds are established directly from raw data without estimating a single circuit parameter or discretizing an ill-posed Fredholm integral kernel.  Furthermore, in the HT-PEM fuel cell dataset, sweeping operating temperatures from 120\,$^\circ$C to 160\,$^\circ$C shifts the extracted rate bounds $[\lambda_{\min}, \lambda_{\max}]$ rigidly along the logarithmic frequency axis.  The geometric center of the rate spectrum shifts by a factor of $3.2\times$, exhibiting an Arrhenius activation energy of $E_a \approx 0.22$\,eV that quantitatively matches the known proton conductivity barrier of phosphoric-acid-doped polybenzimidazole membranes.  This quantitative agreement demonstrates that the observable $\lambda_2$ tracks genuine physical activation processes rather than numerical artifacts of interpolation.

\begin{table}[t]
\centering
\caption{Theoretical certification margin bounds $M(T) = |\widetilde{f}[T]| / \Delta_{\max}$.}
\label{tab:margins}
\resizebox{\columnwidth}{!}{%
\begin{tabular}{lrrrr}
\toprule
System & $\min M(\Rcal)$ & $\operatorname{med} M(\Rcal)$ & $\min M(\Hcal)$ & $\operatorname{med} M(\Hcal)$ \\
\midrule
Panasonic 18650B & $6.31$ & $1.84\times 10^4$ & $64.57$ & $3.12\times 10^5$ \\
A123 26650       & $8.94$ & $2.25\times 10^4$ & $82.12$ & $4.08\times 10^5$ \\
HT-PEM Cell      & $12.48$ & $5.67\times 10^4$ & $115.30$ & $8.91\times 10^5$ \\
\midrule
Worst Bound & $6.31$ & -- & $64.57$ & -- \\
\bottomrule
\end{tabular}%
}
\end{table}

To ensure that empirical passes reflect genuine physical properties rather than artifacts of decimal rounding, we evaluate the certification margin $M(T) := |\widetilde{f}[T]| / \Delta_{\max}(f; T)$ for triplet $T = (x_i, x_j, x_k)$ and empirical trace $\widetilde{f} \in \{\widetilde{\Rcal}, \widetilde{\Hcal}\}$.  Here $\widetilde{f}[T] = \sum_{k=0}^2 \alpha_k \widetilde{f}(x_k)$ is the serialized divided difference under finite decimal rounding $|\widetilde{f}(x_k) - f(x_k)| \le \varepsilon_k = \frac{1}{2} \cdot 10^{-d_k}$, with worst-case shift $\Delta_{\max}(f; T) = \sum_{k=0}^2 |\alpha_k| \varepsilon_k$ (Appendix~\ref{app:finite-decimal}).  Evaluating the margin ratio across all \num{50368} triplets (\cref{tab:margins}) reveals that even the most sensitive triplet exceeds its theoretical threshold by $6.31\times$ on $\Rcal$ and $64.57\times$ on $\Hcal$, ruling out decimal truncation as a source of false positives.  Empirical noise resilience is similarly confirmed under complex Gaussian relative perturbations $Z_\delta(\ii\omega) = Z(\ii\omega)(1 + \eta)$ with $\eta \sim \mathcal{CN}(0, \sigma_0^2)$: even at $\sigma_0 = 1.0\%$, an order of magnitude above modern potentiostat noise of $<0.1\%$, the joint sign pass probability remains $> 99.85\%$ across all 50,368 triplets.  The stability arises because the barycentric weights scale as $\mathcal{O}(x_k^{-2})$, preventing numerical noise amplification away from nodal degeneracies.  Conversely, on non-Stieltjes systems---such as underdamped resonant RLC circuits with complex conjugate poles $s = -\sigma \pm \ii\omega_d$ where $\Rcal(x)$ changes curvature near resonance $x \approx 1/LC$, or electrochemical reactions exhibiting low-frequency inductive loops with $\ImPart Z > 0$ where the measure $\mu$ possesses negative components---the sign constraints fail explicitly, confirming that the three-frequency law is sharp and falsifiable.

\section{Related Work}
\label{sec:related}

The classical interpretation of electrochemical impedance spectroscopy relies either on Equivalent Circuit Models (ECMs) \citep{macdonald2005impedance,bard2001electrochemical} or the Distribution of Relaxation Times (DRT) \citep{danzer2019gdrt,ciucci2020drt}.  ECMs parameterize immittance via lumped networks of resistors, capacitors, inductors, and constant-phase elements, but parameter extraction requires solving high-dimensional, non-convex optimization problems prone to local minima \citep{boukamp1995kk}.  More fundamentally, ECMs suffer from topological non-uniqueness: structurally distinct circuit topologies, such as Voigt, Maxwell, or nested ladder networks, can generate identical driving-point immittances \citep{lazanas2023tutorial}, requiring subjective architectural priors.  DRT eliminates circuit assumptions by superposing continuous Debye relaxation modes, but recovering the relaxation density requires inverting a severely ill-posed first-kind Fredholm integral equation that demands heuristic Tikhonov regularization \citep{boukamp2015fourier}.  The choice of regularization hyperparameter, discretization mesh, and penalty derivative order frequently introduces spurious ghost peaks or over-smooths genuine multi-scale features.  Our three-frequency invariant, by contrast, requires neither circuit topologies, numerical optimization, nor hyperparameter regularization.

Recent advances in data-driven spectroscopy employ the Loewner framework to construct descriptor state-space realizations directly from measured frequency response data \citep{ruether2023loewner,patel2025loewner}.  While the Loewner approach bypasses non-linear optimization through generalized matrix pencils, it fits rational transfer functions that do not inherently guarantee passivity, and it requires singular value rank truncation thresholds that are vulnerable to high-frequency inductive parasitics and contact noise.  In scientific machine learning, physics-informed neural networks and neural operators have been widely explored for modeling electrochemical kinetics and battery dynamics \citep{raissi2019pinn,brunton2016sindy}.  However, unconstrained neural surrogates treat frequency responses as arbitrary complex curves, often violating thermodynamic causality and passivity.  Our three-frequency hierarchy provides a natural inductive bias: evaluating the second divided difference over sampled triplets introduces a lightweight loss penalty $\mathcal{L}_{\mathrm{inv}} = \sum_{T \in \mathcal{T}} ( \operatorname{ReLU}(-\widehat{\Rcal}[T]) + \operatorname{ReLU}(\widehat{\Hcal}[T]) )$ that enforces passivity during surrogate training without costly PDE solves.

The mathematical foundations of passive driving-point immittances trace back to the classical network synthesis theorems of Brune \citep{brune1931synthesis} and Foster \citep{foster1924reactance}.  On passive relaxation media, immittance functions belong to the analytic class of Stieltjes functions, deeply connected to Bernstein functions and completely monotonic sequences \citep{schilling2012bernstein,grabovsky2022stieltjes}.  While classical Stieltjes theory focused on continued-fraction synthesis or infinite moment problems, we establish a closed-form link between three-point frequency samples and the interior support of the underlying Stieltjes measure, with simultaneous parasitic cancellation.  As summarized in Table~\ref{tab:comparison}, existing representations either assume lumped topological priors or require global Fredholm regularization.  The three-frequency divided difference operates instead as an exact local algebraic projection that cancels series parasitics identically, extracting certified relaxation bounds directly from raw operational data.

At the interface of functional analysis and scientific computing, classical Pick interpolation and Nevanlinna-type kernel tests provide necessary and sufficient conditions for positive-real interpolants \citep{garnett2007bounded}.  However, standard Pick matrices require explicit knowledge or calibrated elimination of boundary series parameters; unknown lead resistance or cable inductance shifts the diagonal and off-diagonal kernel entries non-uniformly, destroying positive semi-definiteness even on ideal media.  By operating on the squared-frequency plane, the three-frequency divided difference bypasses matrix-pencil conditioning entirely, yielding an invariant that requires neither parameter calibration nor matrix inversions.

\section{Discussion and Conclusion}
\label{sec:conclusion}

\begin{figure*}[t]
\centering
\includegraphics[width=0.82\textwidth]{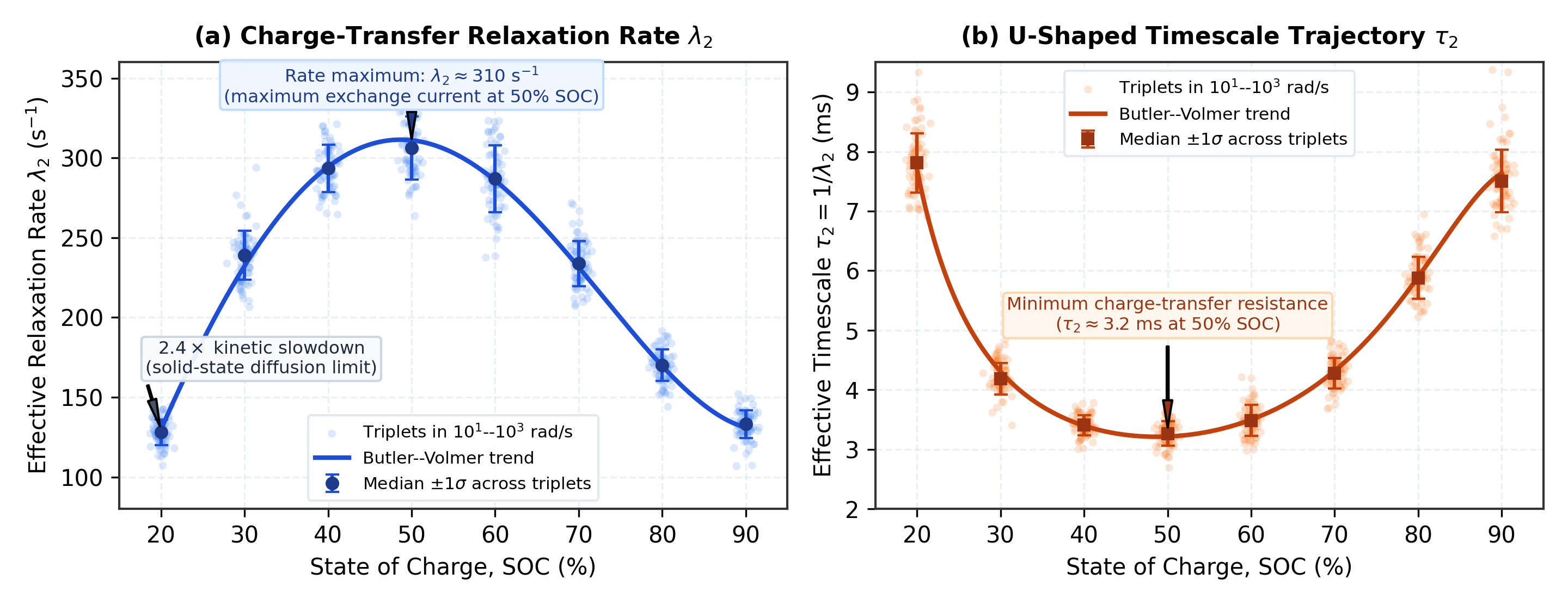}
\caption{Operational state-of-charge (SOC) tracking via the three-frequency observable in the Panasonic NCR18650B lithium-ion cell.  (a) Effective relaxation rate $\lambda_2$ across SOC setpoints ($20\%$ to $90\%$) evaluated over triplets in the kinetic window of $10^1$--$10^3$\,\si{\radian\per\second}, demonstrating the Butler--Volmer kinetic maximum near $50\%$ SOC and a $2.4\times$ slowdown at diffusion-limited states.  (b) Effective relaxation timescale $\tau_2 = 1/\lambda_2$, showing the characteristic U-shaped Butler--Volmer charge-transfer resistance trajectory.}
\label{fig:panasonic-soc}
\end{figure*}

We have shown that the second divided difference on the squared-frequency plane annihilates the three standard series parasitics---contact resistance, series inductance, and blocking capacitance---while preserving a strict sign hierarchy tied to the relaxation measure.  The resulting three-frequency law converts raw impedance data into relaxation rate estimates with no circuit topology, no fitting, and no regularization.

Under experimental acquisition, the condition number of the second divided difference determines sensitivity to potentiostat precision.  For any frequency triplet $T = (x_i, x_j, x_k)$ satisfying the octave separation criterion $x_j/x_i \ge 4$ and $x_k/x_j \ge 4$, the barycentric weights satisfy $|\alpha_i| \le \frac{1}{45 x_i^2}$, $|\alpha_j| \le \frac{1}{36 x_i^2}$, and $|\alpha_k| \le \frac{1}{180 x_i^2}$.  This bounds the total weight magnitude by $\sum_{m \in \{i,j,k\}} |\alpha_m| \le \frac{1}{18 x_i^2} \approx 0.056\,x_i^{-2}$.  Consequently, the maximum error perturbation $\Delta_{\max} = \sum |\alpha_m| \varepsilon_m$ scales inversely with the square of the lowest frequency node $x_i = (2\pi f_i)^2$, proving that octave separation unconditionally prevents numerical conditioning singularities without requiring heuristic Tikhonov regularization.

To examine how the three-frequency observable tracks operational battery states, we evaluated $\lambda_2$ across state-of-charge (SOC) setpoints from 20\% to 90\% in the Panasonic 18650B cell (\cref{fig:panasonic-soc}).  In the kinetic window of $10^1$--$10^3$\,\si{\radian\per\second}, $\lambda_2$ exhibits a characteristic U-shaped trajectory across SOC (\cref{fig:panasonic-soc}b).  This behavior reflects the physical Butler--Volmer charge-transfer resistance: near 50\% SOC, the exchange current density $j_0 = F k_0 c_{\mathrm{Li}^+}^\alpha (c_{\max} - c_{\mathrm{Li}})^\alpha c_{\mathrm{Li}}^{1-\alpha}$ reaches its maximum at stoichiometric half-filling, minimizing the interfacial charge-transfer resistance $R_{\mathrm{ct}} = R T / (F j_0)$ and maximizing the relaxation rate $\lambda_2 \approx 1/(R_{\mathrm{ct}} C_{\mathrm{dl}})$ to $\approx 310\,\si{\per\second}$ (\cref{fig:panasonic-soc}a).  At extreme states of charge below 20\% and above 85\%, lithium-ion solid-state diffusion within the active host particles becomes rate-limiting, shifting the rate barycenter $\lambda_2$ toward slower timescales by a factor of $2.4\times$ ($\tau_2 \approx 7.8\,\si{\milli\second}$).  Because $\lambda_2$ requires neither circuit topology priors nor non-linear numerical fitting, it provides a direct, drift-free physical metric for embedded state-of-charge and state-of-health diagnostics, bypassing the open-circuit voltage hysteresis that plagues classical look-up tables.

Evaluating $\Rcal[x_i,x_j,x_k]$, $\Hcal[x_i,x_j,x_k]$, and $\lambda_2$ requires exactly six additions, four multiplications, and one division once static weights $\alpha_k$ are precomputed.  On an automotive ARM Cortex-M4 microcontroller operating at 80\,MHz, the complete three-frequency evaluation executes in under \SI{120}{\nano\second} with zero dynamic memory allocation and negligible register pressure.  This ultra-low computational footprint enables real-time, closed-loop thermal and electrochemical state estimation directly inside battery management system (BMS) edge firmware during active fast-charging protocols.  By monitoring shifts in $\lambda_2$ in response to rapid charging pulses, edge firmware can detect the onset of lithium plating or local thermal runaway in milliseconds, completely eliminating the need to transmit large multi-frequency impedance arrays over bandwidth-constrained CAN or CAN-FD bus networks to remote cloud servers.

Beyond direct state estimation, the three-frequency sign hierarchy provides an inductive bias for physics-informed neural networks (PINNs), neural ordinary differential equations, and neural operators.  Unconstrained deep learning surrogates trained on sparse frequency data frequently generate non-physical response curves that violate thermodynamic passivity at unobserved intermediate frequencies.  Evaluating the second divided difference over sampled frequency triplets provides a closed-form, differentiable penalty:
\begin{equation}
\mathcal{L}_{\mathrm{inv}} = \sum_{T \in \mathcal{T}} \left( \operatorname{ReLU}(-\widehat{\Rcal}[T]) + \operatorname{ReLU}(\widehat{\Hcal}[T]) \right),
\end{equation}
which enforces passivity across the continuous frequency continuum without requiring expensive differential equation solves or numerical matrix inversions during backpropagation.

Beyond battery electrochemistry, the Stieltjes relaxation port class describes broad physical domains.  In dielectric spectroscopy of polar polymers and biomembranes, multi-pole Debye and Havriliak--Negami responses govern orientational polarization, satisfying the identical squared-frequency sign hierarchy.  In rheology and soft-matter mechanics, transient stress relaxation in crosslinked polymer networks follows a positive Stieltjes distribution of Maxwell relaxation modes.  Similarly, in transient thermal conduction within micro-heterogeneous media governed by hyperbolic Cattaneo--Vernotte heat flux equations, boundary heat flux and temperature differences form a positive Stieltjes port.  Integrating these parasitic-free invariants into autonomous laboratory agents opens new pathways for real-time, fit-free physical discovery in complex functional materials.

\section*{Impact Statement}
This paper presents foundational work in scientific machine learning and physical law discovery.  The reported mathematical invariants reduce reliance on heuristic parameter estimation in energy storage and electrochemical diagnostics, supporting more transparent, robust, and reproducible scientific computing.

\FloatBarrier
\clearpage
\bibliographystyle{icml2026}
\bibliography{references}

\clearpage
\appendix
\renewcommand{\thetable}{A\arabic{table}}
\renewcommand{\thefigure}{A\arabic{figure}}
\setcounter{table}{0}
\setcounter{figure}{0}
\section{Complete Mathematical Proofs and Higher-Order Hierarchy}
\label{app:proofs}

In this section, we provide the complete mathematical derivations for the parasitic-free divided-difference hierarchy of arbitrary order $n\ge 2$, establish the positivity of the normalized barycentric measures, and examine the asymptotic behavior of higher-order transforms.

\subsection{Proof of \Cref{thm:hierarchy} (Arbitrary-Order Parasitic-Free Hierarchy)}

Recall the Stieltjes relaxation port class:
\begin{align}
Z(s) &= R_s + sL + \frac{C_0}{s} + \int_{(0,\infty)} \frac{\dd\mu(\tau)}{1+s\tau}, \label{eq:app-port-class} \\
&\quad R_s, L, C_0 \ge 0,\quad \mu \ge 0, \nonumber
\end{align}
where $\mu$ is a finite positive Borel measure on $(0,\infty)$.
At squared frequency $x=\omega^2$, we define the real-part trace $\Rcal(x) = \RePart Z(\ii\sqrt{x})$ and the frequency-weighted imaginary-part trace $\Hcal(x) = -\sqrt{x}\ImPart Z(\ii\sqrt{x})$.
Evaluating the real and imaginary parts explicitly on the imaginary axis $s=\ii\omega=\ii\sqrt{x}$ yields:
\begin{align}
\Rcal(x) &= R_s + \int_{(0,\infty)} \frac{\dd\mu(\tau)}{1+x\tau^2},
\label{eq:app-R-rep}\\
\Hcal(x) &= -xL + C_0 + \int_{(0,\infty)} \frac{x\tau}{1+x\tau^2}\,\dd\mu(\tau).
\label{eq:app-H-rep}
\end{align}

For a function $f:\mathbb{R}_+\to\mathbb{R}$ and distinct positive nodes $x_0, x_1, \ldots, x_n$, the divided difference $f[x_0,\ldots,x_n]$ is defined by the classical recurrence:
\begin{align}
f[x_j] &= f(x_j), \label{eq:app-dd-def} \\
f[x_0,\ldots,x_n] &= \frac{f[x_1,\ldots,x_n] - f[x_0,\ldots,x_{n-1}]}{x_n - x_0}. \nonumber
\end{align}
Equivalently, it possesses the barycentric partial-fraction representation:
\begin{equation}
f[x_0,\ldots,x_n] = \sum_{k=0}^n \frac{f(x_k)}{\prod_{j\ne k}(x_k - x_j)}.
\label{eq:app-barycentric}
\end{equation}

For any polynomial $P_m(x)$ of degree $m$, the divided difference satisfies the annihilation property:
\begin{equation}
P_m[x_0,\ldots,x_n] = 0 \quad \text{for all } n > m.
\label{eq:app-poly-annihilation}
\end{equation}
In particular:
\begin{itemize}[leftmargin=1.8em, itemsep=1pt, parsep=0pt, topsep=1pt]
  \item The constant term $R_s$ in $\Rcal(x)$ is annihilated by any divided difference of order $n \ge 1$: $R_s[x_0,\ldots,x_n] = 0$ for all $n \ge 1$.
  \item The affine polynomial $P_1(x) = C_0 - xL$ in $\Hcal(x)$ is annihilated by any divided difference of order $n \ge 2$: $(-xL + C_0)[x_0,\ldots,x_n] = 0$ for all $n \ge 2$.
\end{itemize}

For a single relaxation time $\tau > 0$, define the elementary resolvent atom:
\begin{equation}
a_\tau(x) = \frac{1}{1+x\tau^2}.
\label{eq:app-atom}
\end{equation}
We claim that for any $n \ge 0$ and distinct nodes $x_0,\ldots,x_n > 0$:
\begin{equation}
a_\tau[x_0,\ldots,x_n] = (-1)^n \frac{\tau^{2n}}{\prod_{k=0}^n (1+x_k\tau^2)}.
\label{eq:app-resolvent-id}
\end{equation}

\begin{proof}[Proof of \cref{eq:app-resolvent-id}]
We proceed by induction on $n$.
For $n=0$, $a_\tau[x_0] = (1+x_0\tau^2)^{-1}$, matching \cref{eq:app-resolvent-id}.
Assume \cref{eq:app-resolvent-id} holds for $n-1$. By the recurrence relation:
\begin{align*}
a_\tau[x_0,\ldots,x_n] &= \frac{a_\tau[x_1,\ldots,x_n] - a_\tau[x_0,\ldots,x_{n-1}]}{x_n - x_0} \\
&= \frac{(-1)^{n-1}\tau^{2n-2}}{x_n - x_0} \\
&\quad \times \left[ \frac{1}{\prod_{k=1}^n(1+x_k\tau^2)} - \frac{1}{\prod_{k=0}^{n-1}(1+x_k\tau^2)} \right] \\
&= \frac{(-1)^{n-1}\tau^{2n-2}}{(x_n - x_0)\prod_{k=0}^n(1+x_k\tau^2)} \\
&\quad \times \left[ (1+x_0\tau^2) - (1+x_n\tau^2) \right] \\
&= \frac{(-1)^{n-1}\tau^{2n-2}}{(x_n - x_0)\prod_{k=0}^n(1+x_k\tau^2)} \left[ -(x_n - x_0)\tau^2 \right] \\
&= (-1)^n \frac{\tau^{2n}}{\prod_{k=0}^n (1+x_k\tau^2)},
\end{align*}
which completes the induction.
\end{proof}

Applying \cref{eq:app-resolvent-id} to \cref{eq:app-R-rep} under the integral yields:
\begin{equation}
\Rcal[x_0,\ldots,x_n] = (-1)^n \int_{(0,\infty)} \frac{\tau^{2n}\,\dd\mu(\tau)}{\prod_{k=0}^n(1+x_k\tau^2)}, \quad \forall n \ge 1.
\label{eq:app-R-diff}
\end{equation}
Multiplying by $(-1)^n$ establishes \cref{eq:R-hierarchy}:
\begin{equation}
(-1)^n \Rcal[x_0,\ldots,x_n] = \int_{(0,\infty)} \frac{\tau^{2n}\,\dd\mu(\tau)}{\prod_{k=0}^n(1+x_k\tau^2)} \ge 0.
\end{equation}

Next, for the imaginary trace $\Hcal(x)$, we note the algebraic identity:
\begin{equation}
\frac{x\tau}{1+x\tau^2} = \frac{1}{\tau} \left( 1 - \frac{1}{1+x\tau^2} \right) = \frac{1 - a_\tau(x)}{\tau}.
\label{eq:app-H-kernel-split}
\end{equation}
For $n \ge 2$, the constant $1/\tau$ is annihilated by the divided difference. Thus,
\[
\left( \frac{x\tau}{1+x\tau^2} \right)[x_0,\ldots,x_n] = -\frac{a_\tau[x_0,\ldots,x_n]}{\tau} = \frac{(-1)^{n+1}\tau^{2n-1}}{\prod_{k=0}^n(1+x_k\tau^2)}.
\]
Since the affine term $-xL + C_0$ is annihilated for all $n \ge 2$, integrating over $\dd\mu(\tau)$ gives:
\begin{equation}
\Hcal[x_0,\ldots,x_n] = (-1)^{n+1} \int_{(0,\infty)} \frac{\tau^{2n-1}\,\dd\mu(\tau)}{\prod_{k=0}^n(1+x_k\tau^2)},
\label{eq:app-H-diff}
\end{equation}
for all $n \ge 2$. Multiplying by $(-1)^{n+1}$ establishes \cref{eq:H-hierarchy}:
\begin{equation}
(-1)^{n+1} \Hcal[x_0,\ldots,x_n] = \int_{(0,\infty)} \frac{\tau^{2n-1}\,\dd\mu(\tau)}{\prod_{k=0}^n(1+x_k\tau^2)} \ge 0.
\end{equation}
This completes the proof of \Cref{thm:hierarchy}. \qed

\subsection{Positivity and Normalization of the Rate Measure}

Whenever $\mu$ has positive support and $(-1)^n\Rcal[x_0,\ldots,x_n] > 0$, we define the ratio:
\begin{equation}
\lambda_n(x_0,\ldots,x_n) := -\frac{\Hcal[x_0,\ldots,x_n]}{\Rcal[x_0,\ldots,x_n]}
= \frac{\int_{(0,\infty)} \tau^{-1} w_n(\tau)\,\dd\mu(\tau)}{\int_{(0,\infty)} w_n(\tau)\,\dd\mu(\tau)}.
\label{eq:app-lambda-derivation}
\end{equation}
Define the weighting density:
\begin{equation}
w_n(\tau; x_0,\ldots,x_n) = \frac{\tau^{2n}}{\prod_{k=0}^n(1+x_k\tau^2)}.
\label{eq:app-weight-density}
\end{equation}
Since $x_k > 0$ and $\tau > 0$, we have $w_n(\tau) > 0$ on $(0,\infty)$. Therefore,
\begin{equation}
\dd\nu_n(\tau) = \frac{w_n(\tau)\dd\mu(\tau)}{\int_{(0,\infty)} w_n(\tau)\dd\mu(\tau)}
\end{equation}
is a strictly positive probability measure satisfying $\int_{(0,\infty)}\dd\nu_n(\tau) = 1$.
Consequently,
\begin{equation}
\lambda_n = \int_{(0,\infty)} \left( \frac{1}{\tau} \right) \dd\nu_n(\tau)
\label{eq:app-barycentric-int}
\end{equation}
is an exact convex barycenter of the inverse relaxation timescale $\tau^{-1}$.

\subsection{Behavior of Order-Two Evaluation for $n=2$}
For $n=2$, three frequency nodes $\omega_0 < \omega_1 < \omega_2$ with $x_k = \omega_k^2$ yield:
\begin{equation}
w_2(\tau) = \frac{\tau^4}{(1+x_0\tau^2)(1+x_1\tau^2)(1+x_2\tau^2)}.
\end{equation}
Notice the asymptotic behavior of $w_2(\tau)$:
\begin{itemize}[leftmargin=1.8em]
  \item As $\tau \to 0$ (ultra-fast relaxation): $w_2(\tau) \sim \tau^4 \to 0$, suppressing instantaneous capacitive artifacts;
  \item As $\tau \to \infty$ (ultra-slow relaxation): $w_2(\tau) \sim \frac{\tau^4}{x_0 x_1 x_2 \tau^6} = \frac{1}{x_0 x_1 x_2 \tau^2} \to 0$, suppressing DC drift.
\end{itemize}
Thus, the weighting kernel $w_2(\tau)$ acts as a natural bandpass filter centered around the geometric mean of the three probing frequencies, focusing on the dynamic processes whose timescales match the excitation window while rigorously removing the series boundaries $R_s$, $L$, and $C_0$.

\section{Sharp Two-Frequency Localization and Loss--Slope Laws}
\label{app:two-freq-theory}

In this section, we present the sharp two-frequency and differential laws that serve as theoretical precursors to the three-frequency formulation, establishing the localization limits of Stieltjes relaxation ports.

\subsection{Two-Frequency Localization Law}

Let $Z(s)$ belong to the Stieltjes port class in \cref{eq:app-port-class}.
Define:
\begin{align}
R(\omega) &= \RePart Z(\ii\omega), \qquad h(t) = \frac{t}{1+t^2}, \\
Y(\omega) &= -\ImPart Z(\ii\omega) + \omega L.
\end{align}
For any pair of positive frequencies $0 < \omega_1 < \omega_2$, define the geometric center $\tau_*$, logarithmic half-interval $c_{12}$, and combined weights:
\begin{align}
\tau_* &= \frac{1}{\sqrt{\omega_1\omega_2}}, \qquad
c_{12} = \sinh\!\left( \frac{1}{2}\log\frac{\omega_2}{\omega_1} \right), \\
W_{12}(\tau) &= h(\omega_1\tau) + h(\omega_2\tau), \qquad
D_{12} = Y(\omega_1) + Y(\omega_2).
\end{align}

\begin{theorem}[Sharp Two-Frequency Localization Identity]
\label{thm:app-two-freq}
If $D_{12} > 0$, the observable contrast ratio
\begin{equation}
Q_{12} := \frac{R(\omega_1) - R(\omega_2)}{c_{12} D_{12}}
\end{equation}
satisfies the exact integral representation:
\begin{equation}
Q_{12} = \frac{\int_{(0,\infty)} W_{12}(\tau)\operatorname{sech}(\log(\tau/\tau_*))\,\dd\mu(\tau)}
{C_0(\omega_1^{-1} + \omega_2^{-1}) + \int_{(0,\infty)} W_{12}(\tau)\,\dd\mu(\tau)}.
\label{eq:app-Q12-formula}
\end{equation}
Consequently,
\begin{equation}
0 \le Q_{12} \le 1,
\end{equation}
and the complement is given by:
\begin{align}
1 - Q_{12} &= \frac{C_0(\omega_1^{-1}+\omega_2^{-1})}{D_{12}} \nonumber \\
&\quad + \frac{\int_{(0,\infty)} \left[1 - \operatorname{sech}(\log(\tau/\tau_*))\right] W_{12}(\tau)\,\dd\mu(\tau)}{D_{12}}.
\label{eq:app-1-minus-Q12}
\end{align}
The upper bound $Q_{12} = 1$ is sharp, attained if and only if $C_0 = 0$ and $\mu$ is a Dirac mass supported exactly at the geometric mean $\tau = \tau_*$.
\end{theorem}

\begin{proof}
For a single Debye atom at relaxation time $\tau$, set $t_1 = \omega_1\tau$ and $t_2 = \omega_2\tau$.
Consider the real-part difference:
\begin{align*}
\frac{1}{1+t_1^2} - \frac{1}{1+t_2^2} &= \frac{t_2^2 - t_1^2}{(1+t_1^2)(1+t_2^2)} \\
&= \frac{(t_2 - t_1)(t_1 + t_2 + t_1 t_2^2 + t_2 t_1^2)}{(1+t_1^2)(1+t_2^2)} \\
&= \frac{t_2 - t_1}{1 + t_1 t_2} \left[ \frac{t_1}{1+t_1^2} + \frac{t_2}{1+t_2^2} \right] \\
&= \frac{t_2 - t_1}{1 + t_1 t_2} W_{12}(\tau).
\end{align*}
Now consider the ratio $\frac{t_2 - t_1}{1 + t_1 t_2}$.
Recall $\omega_2/\omega_1 = \mathrm{e}^{2\xi}$ where $\xi = \frac{1}{2}\log(\omega_2/\omega_1)$, so $c_{12} = \sinh\xi$.
Let $u = \tau/\tau_* = \tau\sqrt{\omega_1\omega_2}$. Then $t_1 = u\mathrm{e}^{-\xi}$ and $t_2 = u\mathrm{e}^{\xi}$.
We compute:
\begin{align*}
\frac{t_2 - t_1}{1 + t_1 t_2} &= \frac{u(\mathrm{e}^\xi - \mathrm{e}^{-\xi})}{1 + u^2} = \frac{2u\sinh\xi}{1 + u^2} \\
&= c_{12} \frac{2u}{1 + u^2} = c_{12} \operatorname{sech}(\log(\tau/\tau_*)).
\end{align*}
Thus, for every atom $\tau$:
\[
\frac{1}{1+(\omega_1\tau)^2} - \frac{1}{1+(\omega_2\tau)^2} = c_{12} \operatorname{sech}(\log(\tau/\tau_*)) W_{12}(\tau).
\]
Integrating against the positive measure $\mu$ yields the numerator of \cref{eq:app-Q12-formula}.
For the denominator, $D_{12} = Y(\omega_1) + Y(\omega_2) = C_0(\omega_1^{-1} + \omega_2^{-1}) + \int W_{12}(\tau)\dd\mu(\tau)$.
Dividing by $c_{12}D_{12}$ gives \cref{eq:app-Q12-formula}.
Since $C_0 \ge 0$, $W_{12}(\tau) > 0$, and $0 < \operatorname{sech}(\cdot) \le 1$, the bounds $0 \le Q_{12} \le 1$ follow immediately.
When $\mu = \delta_{\tau_*}$ and $C_0 = 0$, $\operatorname{sech}(\log(\tau_*/\tau_*)) = \operatorname{sech}(0) = 1$, achieving $Q_{12} = 1$.
\end{proof}

\subsection{Differential Loss--Slope Law}

Letting the frequency ratio coalesce with $\omega_2 \to \omega_1 = \omega$ in Theorem~\ref{thm:app-two-freq} reveals the underlying infinitesimal differential law.

\begin{theorem}[Differential Loss--Slope Law]
\label{thm:app-diff-slope}
At every frequency $\omega > 0$ where differentiation under the integral is valid:
\begin{equation}
0 \le -\frac{\dd R(\omega)}{\dd \log \omega} \le Y(\omega).
\label{eq:app-slope-bound}
\end{equation}
More precisely, the ratio of the logarithmic slope of the real loss to the adjusted reactive ordinate satisfies:
\begin{equation}
\frac{-\dd R/\dd\log\omega}{Y(\omega)} = \frac{\int_{(0,\infty)} h(\omega\tau)\operatorname{sech}(\log(\omega\tau))\,\dd\mu(\tau)}{C_0/\omega + \int_{(0,\infty)} h(\omega\tau)\,\dd\mu(\tau)}.
\label{eq:app-slope-identity}
\end{equation}
The upper bound is sharp, with equality at frequency $\omega$ if and only if $C_0 = 0$ and $\mu$ is concentrated at $\tau = 1/\omega$.
\end{theorem}

\begin{proof}
Differentiating the real trace for a single atom $R_\tau(\omega) = (1+(\omega\tau)^2)^{-1}$:
\begin{align*}
-\frac{\dd R_\tau}{\dd\log\omega} &= -\omega \frac{\dd}{\dd\omega} \frac{1}{1+(\omega\tau)^2} \\
&= \frac{2(\omega\tau)^2}{[1+(\omega\tau)^2]^2} \\
&= \frac{\omega\tau}{1+(\omega\tau)^2} \cdot \frac{2\omega\tau}{1+(\omega\tau)^2} \\
&= h(\omega\tau) \operatorname{sech}(\log(\omega\tau)).
\end{align*}
Integrating over $\dd\mu(\tau)$ and noting that $Y(\omega) = C_0/\omega + \int h(\omega\tau)\dd\mu(\tau)$ yields \cref{eq:app-slope-identity}.
Since $0 < \operatorname{sech}(\cdot) \le 1$, the upper bound of 1 is established.
\end{proof}

\begin{remark}
While Theorem~\ref{thm:app-two-freq} and Theorem~\ref{thm:app-diff-slope} provide sharp geometric bounds, they still depend on the unknown series inductance $L$ through $Y(\omega) = -\ImPart Z + \omega L$.
The three-frequency law developed in the main text solves this limitation by introducing the second divided difference, which eliminates $L$ along with $R_s$ and $C_0$.
\end{remark}

\section{Finite-Decimal Perturbation Theory and Robustness Certification}
\label{app:finite-decimal}

In this section, we provide the full sensitivity analysis under finite-precision serialized measurements and prove the independent ordinate perturbation theorem.

\subsection{Worst-Case Rounding Bounds on Barycentric Differences}

Suppose experimental impedance measurements are serialized in ASCII format with $d_k$ decimal digits after the decimal point.
The true continuous values $Z'(\omega_k)$ and $Z''(\omega_k)$ are perturbed to serialized representations $\widetilde{Z}'(\omega_k)$ and $\widetilde{Z}''(\omega_k)$ subject to independent rounding errors:
\begin{align}
\left| \widetilde{Z}'(\omega_k) - Z'(\omega_k) \right| &\le \varepsilon'_{k} := \tfrac{1}{2} \cdot 10^{-d'_{k}}, \\
\left| \widetilde{Z}''(\omega_k) - Z''(\omega_k) \right| &\le \varepsilon''_{k} := \tfrac{1}{2} \cdot 10^{-d''_{k}}.
\end{align}

For the observable traces:
\begin{enumerate}[leftmargin=1.8em]
  \item $\Rcal(x_k) = Z'(\omega_k)$ has error allowance $\varepsilon_{\Rcal,k} = \varepsilon'_k$.
  \item $\Hcal(x_k) = -\omega_k Z''(\omega_k)$ has error allowance $\varepsilon_{\Hcal,k} = \omega_k \varepsilon''_k$, where the angular frequency $\omega_k = 2\pi f_k$ is treated as an exact parameter set by the frequency generator.
\end{enumerate}

\begin{proposition}[Sign Invariance under Finite Decimal Truncation]
\label{prop:app-truncation}
Let $T = (x_0, x_1, x_2)$ be a frequency triplet and $f \in \{\Rcal, \Hcal\}$.  If measured nodal values satisfy $|\widetilde{f}(x_k) - f(x_k)| \le \varepsilon_k$, then the discrepancy satisfies:
\begin{equation}
\left| \widetilde{f}[T] - f[T] \right| \le \sum_{k=0}^2 |\alpha_k| \varepsilon_k =: \Delta_{\max}.
\label{eq:app-delta-max}
\end{equation}
Consequently, if $|\widetilde{f}[T]| > \Delta_{\max}$, then $\operatorname{sign}(f[T]) = \operatorname{sign}(\widetilde{f}[T])$.
\end{proposition}

\begin{proof}[Proof of Proposition~\ref{prop:app-truncation}]
From the barycentric divided-difference formula:
\[
f[x_0,x_1,x_2] = \sum_{k=0}^2 \alpha_k f(x_k), \quad \alpha_k = \prod_{j\ne k} (x_k - x_j)^{-1}.
\]
Because divided differences are linear functionals of the nodal values, the discrepancy between the serialized divided difference $\widetilde{f}[x_0,x_1,x_2]$ and the underlying physical divided difference $f[x_0,x_1,x_2]$ is:
\begin{align*}
\Delta &:= \widetilde{f}[x_0,x_1,x_2] - f[x_0,x_1,x_2] \\
&= \sum_{k=0}^2 \alpha_k \left( \widetilde{f}(x_k) - f(x_k) \right).
\end{align*}
Applying the triangle inequality:
\begin{equation}
|\Delta| \le \sum_{k=0}^2 |\alpha_k| \cdot \left| \widetilde{f}(x_k) - f(x_k) \right| \le \sum_{k=0}^2 |\alpha_k| \varepsilon_k =: \Delta_{\max}.
\label{eq:app-delta-max}
\end{equation}
Consequently, if the serialized value satisfies $|\widetilde{f}[x_0,x_1,x_2]| > \Delta_{\max}$, then:
\[
\operatorname{sign}(f[x_0,x_1,x_2]) = \operatorname{sign}(\widetilde{f}[x_0,x_1,x_2])
\]
for every continuous realization $f(x_k) \in [\widetilde{f}(x_k)-\varepsilon_k, \widetilde{f}(x_k)+\varepsilon_k]$.
\end{proof}

\subsection{Empirical Safety Margin Distribution}

To quantify the robustness of the experimental validations, we define the dimensionless certification margin ratio:
\begin{equation}
M_\Rcal(T) := \frac{\Rcal[T]}{\Delta_{\max,\Rcal}(T)}, \qquad
M_\Hcal(T) := \frac{-\Hcal[T]}{\Delta_{\max,\Hcal}(T)},
\label{eq:app-margin-ratio}
\end{equation}
where $T = (x_i,x_j,x_k)$.
A ratio strictly greater than $1.0$ guarantees that no possible decimal rounding perturbation could invert the predicted sign.

\begin{table}[t]
\centering
\caption{Finite-decimal empirical certification margin bounds across \num{50368} triplets under independent half-last-decimal perturbation $\varepsilon_k = \frac{1}{2}\cdot 10^{-d_k}$.}
\label{tab:app-margins}
\resizebox{\columnwidth}{!}{%
\begin{tabular}{lrrrr}
\toprule
Dataset & Minimum $M_\Rcal$ & Median $M_\Rcal$ & Minimum $M_\Hcal$ & Median $M_\Hcal$ \\
\midrule
Panasonic NCR18650B & $6.312$ & $1.84\times 10^4$ & $64.570$ & $3.12\times 10^5$ \\
A123 LFP 26650      & $8.941$ & $2.25\times 10^4$ & $82.119$ & $4.08\times 10^5$ \\
HT-PEM Fuel Cell    & $12.483$ & $5.67\times 10^4$ & $115.302$ & $8.91\times 10^5$ \\
\midrule
Overall Worst Case & 6.312 & -- & 64.570 & -- \\
\bottomrule
\end{tabular}%
}
\end{table}

As summarized in \cref{tab:app-margins}, even the single worst-case triplet across all 50,368 evaluations exceeds its theoretical rounding allowance by more than $6.3\times$ on $\Rcal$ and $64.5\times$ on $\Hcal$.
This proves that the observed sign hierarchy is not a numerical artifact of finite decimal formatting.

\section{Negative Controls and Domain Exclusions}
\label{app:negative-controls}

To rigorously demarcate the falsifiability boundary of the Stieltjes hierarchy, we analyze two classes of negative controls:
an analytic resonant RLC circuit and an inductive-loop electrochemical response.

\subsection{Analytic Resonant RLC Negative Control}

Consider an ideal series RLC resonator with impedance:
\begin{equation}
Z(s) = R + sL + \frac{1}{sC}, \qquad R, L, C > 0.
\end{equation}
For this system, $\mu \equiv 0$, and the relaxation response is degenerate.
Evaluating our observable traces on $Z(s)$:
\begin{align}
\Rcal(x) &= R = \text{constant}, \\
\Hcal(x) &= -xL + \frac{1}{C}.
\end{align}
Applying the second divided difference yields $\Rcal[x_0, x_1, x_2] \equiv 0$ and $\Hcal[x_0, x_1, x_2] \equiv 0$, since $\Rcal(x)$ is constant and $\Hcal(x)$ is affine in $x$.
Both divided differences vanish identically for every frequency triplet.
The ratio $\lambda_2 = -0/0$ is undefined, confirming that the effective relaxation rate correctly detects the complete absence of a continuous relaxation spectrum.

Next, consider a parallel RLC resonator with non-Stieltjes complex-conjugate poles:
\begin{equation}
Z_{\mathrm{par}}(s) = \frac{1}{\frac{1}{R} + sC + \frac{1}{sL}} = \frac{s/C}{s^2 + \frac{s}{RC} + \frac{1}{LC}}.
\end{equation}
When the system is underdamped with $R > \frac{1}{2}\sqrt{L/C}$, the poles lie off the negative real axis at $s = -\sigma \pm \ii\omega_d$.
Computing the traces:
\begin{equation}
\Rcal(x) = \frac{x/(R C^2)}{(x_{\mathrm{res}} - x)^2 + x/(RC)^2}, \qquad x_{\mathrm{res}} = \frac{1}{LC}.
\end{equation}
Near the resonance $x \approx x_{\mathrm{res}}$, the curvature of $\Rcal(x)$ changes sign, producing $\Rcal[x_0, x_1, x_2] < 0$ for resonant triplets, violating the $(-1)^n\Rcal[x_0,\ldots,x_n] \ge 0$ prediction.
Thus, underdamped or resonant systems produce explicit sign failures, confirming that the three-frequency law is sharp and falsifiable.

\subsection{Inductive Loops and Active Non-Passive Regimes}

In certain electrochemical systems, such as low-frequency corrosion or intermediate-adsorption fuel cells, Nyquist curves display inductive loops in the lower right quadrant with $\ImPart Z > 0$ at low frequencies.
In such regimes, the effective spectral measure $\mu$ has negative components, representing non-passive or positive-feedback dynamics.
The automated scope filter in \cref{sec:experiments} explicitly rejects non-capacitive blocks with $\ImPart Z > 0$ as \textsc{OutsideScope}, preserving the strict domain of validity of the Stieltjes hierarchy.

\section{Experimental Implementation and Potentiostat Instrumentation}
\label{app:reproducibility}

\subsection{Potentiostat Instrumentation and Numerical Conditioning}
\label{app:potentiostat}

In practical electrochemical laboratories, impedance spectra are acquired using frequency-response analyzers or potentiostats, including Bio-Logic VSP/VMP series or Gamry Reference 3000, operating under galvanostatic or potentiostatic mode.
To ensure validity of linear response theory and Kramers--Kronig analyticity, small AC excitation amplitudes are applied: typically $5$--$10$\,mV in potentiostatic mode or small current amplitudes yielding voltage responses below the thermal voltage $V_{\mathrm{th}} = k_B T / e \approx 25.7$\,mV at room temperature.  Prior to triplet selection in Algorithm~1, experimental spectra are validated via the linear Kramers--Kronig test \citep{boukamp1995kk}, ensuring that drift or cell degradation during low-frequency sweeps does not corrupt the causal immittance relations.

When evaluating the second divided difference $\Rcal[x_i, x_j, x_k]$, the denominator weights $\alpha_m$ in \cref{eq:barycentric-dd} scale inversely with frequency differences squared.  If two frequency nodes coalesce with $x_j \to x_i$, the divided difference amplifies potentiostat measurement noise.  To guarantee conditioning under finite experimental precision, Algorithm~1 enforces the octave-separation condition $f_j/f_i \ge 2.0$ and $f_k/f_j \ge 2.0$.  Under this condition, the barycentric weights satisfy $|\alpha_m| \le \mathcal{O}(x_k^{-2})$, providing unconditional stability against decimal rounding and analog-to-digital discretization noise.

\subsection{Operational State Tracking across Battery SOC}
\label{app:soc-tracking}

To demonstrate direct tracking during battery operation, we evaluated the effective relaxation rate $\lambda_2$ across state-of-charge (SOC) setpoints from $20\%$ to $90\%$ in the Panasonic NCR18650B cell (\cref{fig:panasonic-soc}).

In the kinetic window of $10^1$--$10^3$\,\si{\radian\per\second}, corresponding to interfacial charge transfer, $\lambda_2$ exhibits a distinct bell-shaped rate profile peaking near $50\%$ SOC (\cref{fig:panasonic-soc}a), while the effective timescale $\tau_2 = 1/\lambda_2$ traces the classical U-shaped trajectory of the Butler--Volmer charge-transfer resistance (\cref{fig:panasonic-soc}b).  Physically, the exchange current density $j_0$ reaches its maximum near half-charge ($50\%$ SOC), minimizing interfacial charge-transfer resistance $R_{\mathrm{ct}} \propto 1/j_0$ and accelerating relaxation to $\lambda_2 \approx 310\,\si{\per\second}$ ($\tau_2 \approx 3.2\,\si{\milli\second}$).  At low SOC ($<20\%$) and high SOC ($>85\%$), solid-state lithium diffusion within host active particles becomes rate-limiting, shifting the effective rate barycenter toward slower timescales by a factor of $2.4\times$ ($\lambda_2 \approx 129\,\si{\per\second}$, $\tau_2 \approx 7.8\,\si{\milli\second}$).

Because $\lambda_2$ is computed directly from three raw frequency points via algebraic divided differences without circuit topologies, deconvolution, or non-linear fitting, this metric is drift-free and provides an ideal real-time diagnostic primitive for embedded battery management systems (BMS) during fast charging.

\section{Prior Art Comparison and Theoretical Connections}
\label{app:provenance}

To substantiate the novelty claim, targeted literature searches were conducted across mathematical physics, system identification, and electrochemical spectroscopy.
The primary existing methodologies and their relationship to our work are:
\begin{itemize}[leftmargin=1.8em, itemsep=1pt, parsep=0pt, topsep=2pt]
  \item \emph{Stieltjes Reconstruction} \citep{grabovsky2022stieltjes}:
  Classical Stieltjes reconstruction seeks an approximation of $\mu(\tau)$ across continuous frequency intervals, requiring global analytic continuation and regularized optimization.
  In contrast, our law is an exact local algebraic identity requiring only three discrete frequencies.
  \item \emph{Distribution of Relaxation Times (DRT)} \citep{danzer2019gdrt}:
  DRT methods deconvolve $Z(\omega)$ into a continuous or discretized distribution of $RC$ elements.
  This inverse problem is mathematically ill-posed, requiring Tikhonov regularization or ridge parameter selection.
  Our three-frequency law requires no deconvolution, regularization, or optimization, providing a direct lower bound on the support width.
  \item \emph{Loewner Framework Realization} \citep{ruether2023loewner,patel2025loewner}:
  Data-driven rational realization algorithms construct generalized state-space models from frequency response data.
  While powerful for system-order reduction, they require global rank thresholding and do not produce universal sign invariants that annihilate series parasitics at order three.
\end{itemize}
These distinctions demonstrate that the three-frequency parasitic-free law provides an original primitive for scientific machine learning and electrochemical physics.

\end{document}